\documentclass[3p,times,preprint]{elsarticle}

\usepackage{ecrc}

\volume{00}

\firstpage{1}

\journalname{Neural Networks}

\runauth{}

\CopyrightLine{2024}{Published by Elsevier Ltd.}

\usepackage{amssymb}

\usepackage[figuresright]{rotating}
\usepackage{comment}
\usepackage[hang,tight]{subfigure}
\usepackage{amsmath}
\usepackage{bm}
\usepackage{booktabs}
\usepackage{multirow}

\usepackage{algorithm}
\usepackage{algorithmic}
\usepackage{color}
\usepackage{caption}

\usepackage{float}
\usepackage{array} 

\usepackage{tabularx}
\usepackage{multirow}
\usepackage{epstopdf}
\usepackage{algorithm}
\usepackage{algorithmic}
\usepackage{enumitem}
\usepackage{footnote}
\usepackage{hyperref}
\usepackage{booktabs} 

\newcommand{\modelname}{IFAD}

\usepackage[x11names]{xcolor}
\usepackage{hyperref}
\hypersetup{
  colorlinks=true,
  citecolor=Violet,
  linkcolor=Red,
  urlcolor=Magenta}

\definecolor{burntorange}{rgb}{0.8, 0.33, 0.0}
\definecolor{bluegray}{rgb}{0.0, 0.58, 0.71}

\begin{document}

\begin{frontmatter}


\dochead{}

\title{Iterative Feedback-based Time-Series Anomaly Detection with Adaptive Diffusion Models}



\author[label1]{Chunjing Xiao}
\ead{xiaocj@henu.edu.cn}

\author[label1]{Xianghe Du}
\ead{xianghedu@henu.edu.cn}

\author[label1]{Xueru Song}
\ead{xrsong@henu.edu.cn}

\author[label1]{Yuxia Xue}
\ead{xueyuxia@henu.edu.cn}

\author[label2]{Minghao Wu\corref{cor1}}
\cortext[cor1]{Corresponding author.}
\ead{wmh@juhua.com}

\author[label3]{Kevin Chetty}
\ead{k.chetty@ucl.ac.uk}

\address[label1]{Henan Key Laboratory of Big Data Analysis and Processing, Henan University, Kaifeng 475004, China}
\address[label2]{Juhua Group Corporation, Quzhou 324004, China}
\address[label3]{Faculty of Engineering Sciences, University College London, London WC1E 6BT, UK}




\begin{abstract}
Anomaly detection in time series data is crucial across various applications. To enhance detection performance, imputation techniques, which follow a scheme of observed point selection $\rightarrow$ masked value estimation $\rightarrow$ anomaly determination, have been employed to capture complex correlations in time series data using advanced diffusion models. However, these imputation-based methods heavily rely on the user expertise and might suffer from performance degradation due to data distortion during the imputation process. To address these issues, we propose an Iterative Feedback-based Anomaly Detection framework with adaptive diffusion, IFAD. In this framework, we introduce an iterative feedback-based point selection scheme that identifies suitable normal points without depending on user experience. Further, we develop an adaptive conditional diffusion model with a dynamic weight-based data smoothing strategy, which can adjust the importance of observed points during the imputation process to generate smoothed data and enhance detection performance. Experimental results demonstrate that IFAD achieves significant improvements over state-of-the-art methods.
\end{abstract}



\end{frontmatter}



\section{Introduction}

Multivariate time series anomaly detection aims to identify unusual instances that significantly deviate from the majority of data points within a time series~\cite{zamanzadeh2022deep,li2023deep,mejri2024unsupervised}. This capability allows for early warnings and preventive measures to avert large-scale failures in various applications, such as detecting anomalies in underlying systems~\cite{zhang2016sequential,wang2025mage}, monitoring data integrity in large-scale datasets~\cite{tran2020real}, and identifying sudden changes in key performance indicators (KPIs) for business operations~\cite{xu2018unsupervised}. Numerous detection methods have been developed by leveraging different techniques~\cite{schmidl2022anomaly,blazquez2021review,xu2023deep,xue2024robust}, such as prediction-based~\cite{deng2021graph, yao2022kfreqgan} and reconstruction-based approaches~\cite{xu2022anomaly, zhang2022grelen}. Prediction-based methods construct a model to forecast future data using historical observations, identifying anomalies based on the discrepancy between predicted and actual values. In contrast, reconstruction-based methods focus on reconstructing test data using training samples and detecting anomalies based on reconstruction errors.

However, reconstruction-based and prediction-based methods are prone to performance degradation when dealing with time series data characterized by heterogeneity, complexity, inter-dependencies, and irregularity~\cite{chen2023imdiffusion, xiao2023imputation, blazquez2021review, schmidl2022anomaly}. Hence, imputation-based approaches have been introduced to develop more robust anomaly detection models~\cite{chen2023imdiffusion, xiao2023imputation}. These approaches first select a small set of discrete points as observed data (i.e., known values) while treating the remaining points as masked samples (i.e., missing values). They then estimate the missing values based on the observed data, ultimately detecting anomalies by evaluating the estimation error. By leveraging the powerful capabilities of diffusion models~\cite{ho2020denoising, dhariwal2021diffusion,xiao2024counterfactual}, imputation-based approaches outperform the state-of-the-art reconstruction-based and prediction-based methods~\cite{chen2023imdiffusion, xiao2023imputation}.

Despite significant improvements in detection performance, the imputation-based approach still has certain limitations: (1) The critical step, observed point selection, is often determined based on subjective experience, and some recommended strategies 
may even contradict each other.
For instance, ImDiffusion~\cite{chen2023imdiffusion} suggests selecting observed points at equal intervals along the time dimension. However, DiffAD~\cite{xiao2023imputation} demonstrates that using fixed intervals can result in selecting anomalies as observed points, which adversely affects detection performance. (2) Typical imputation-based methods overlook the differences among observed points during the reverse diffusion (imputation) process. These methods equally treat all observed points as conditions for the diffusion models when estimating masked values. However, the selected observed points may exhibit various characteristics, i.e., they might possess various probabilities of being normal. Hence, different points should offer varying levels of insight for estimating missing values. (3) General imputation-based methods may cause disharmony at the boundaries between missing and observed regions. During the imputation process, the estimated values of missing points might contain some noise, leading to boundary disharmony, since observed values are free from noise. This disharmony can result in distorted estimation errors and incorrect detection outcomes.

To address the limitations of existing approaches, we propose an Iterative Feedback-based Time-series Anomaly Detection framework with adaptive diffusion, called \modelname. 
Our method introduces three tightly integrated and technically novel components that systematically address the aforementioned limitations and enhance the robustness of anomaly detection.
To minimize reliance on subjective experience, we introduce an iterative feedback-based point selection scheme. This scheme identifies optimal observed points through multiple rounds of detection. In the first round, observed points are randomly selected. In subsequent rounds, observed points are chosen based on the anomaly scores obtained from the previous round, i.e., points with lower anomaly scores are more likely to be selected as observed points. 
This iterative scheme provides a feedback loop between detection outcomes and observation selection, enabling adaptive refinement of the observed data. As a result, more normal points are selected as observations, which effectively enhances model performance.

To capture the varying importance of observed points, we design an adaptive conditional diffusion model to enhance detection performance. Building on the Denoising Diffusion Probabilistic Model (DDPM)~\cite{ho2020denoising}, we use the observed points as conditions incorporated into the reverse diffusion process for estimating the values of masked points. We adjust the importance of observed points adaptively during the reverse process, meaning that points with higher probabilities of being normal have a greater influence. 
This adaptive conditional mechanism introduces observation-specific weighting during the reverse process, enabling the diffusion network to focus more on reliable signals and suppress potential noise.

To alleviate the boundary disharmony problem, we introduce a dynamic weight-based data smoothing strategy. This strategy updates the values of the observed points using dynamic weights to smooth the boundaries between observed and missing regions. In the early stages of reverse diffusion, the estimated values of missing points contains considerable noise, leading to distorted boundaries between missing and observed regions. While, as the reverse diffusion process continues, the estimated values progressively approach realistic values, and the distortion degree gradually declines. Hence, as the iterations progress, we update the values of the observed points using realistic observations with rising weights. The bigger the iteration number, the greater the portion of realistic observations incorporated into the reverse diffusion process. 
This gradual smoothing strategy avoids abrupt boundary replacements and yields more natural transitions between observed and imputed regions.
Ultimately, these high-quality estimated values are used to calculate estimation errors for anomaly detection, where points with higher estimation errors are identified as anomalies.

The contributions of this study are threefold:
\begin{itemize}[leftmargin=*] 

    \item 
    We introduce an Iterative Feedback-based time-series Anomaly Detection framework with adaptive diffusion, \modelname, which adaptively identifies more normal points as observations without relying on prior experience, thus improving estimation reliability.    
    \item We propose an adaptive conditional diffusion model that adaptively weights observed points based on their anomaly scores, leading to more accurate estimation of masked values and enhanced anomaly detection.
    \item We develop a dynamic weight-based data smoothing strategy that gradually refines the consistency between observed and estimated regions, reducing boundary distortion and improving detection robustness.   
    \item Extensive experiments on diverse datasets demonstrate the superiority of IFAD over state-of-the-art detection benchmarks. \footnote{Source code is released at {https://github.com/ChunjingXiao/IFAD}}
\end{itemize}

\section{Preliminaries}
\label{preliminary}

In this section, we present a preliminary overview of the time series anomaly detection problem and denoising diffusion probabilistic models that server as the basic background of our proposed model.

\subsection{Problem Formulation}
\label{sec:problem}

We focus on unsupervised anomaly detection for multivariate time series. In the dataset, each sample $\mathcal{X}$ is represented as a set of time points $\{c_1, c_2, ..., c_N\}$, where $c_i \in \mathbb{R}^d$ represents the observation at time $i$. The unsupervised time series anomaly detection problem is to determine whether $c_i$ is anomalous or not. We assume that a few time points are selected as known (observed), and the rest as masked (missing). To detect anomalies, we first adopt time series imputation techniques to estimate the values of masked points. Then, we identify anomalous points by comparing the estimation errors between the real values and estimated values. The higher the estimation errors, the more likely the point are anomalous.

\subsection{Diffusion Models}
\label{problem}

The diffusion model~\cite{sohl2015deep} is a well-known generative model that draws inspiration from non-equilibrium thermodynamics. Diffusion models follow a two-step process for data generation~\cite{zhong2024adaptive,xiao2024diffusion}. Firstly, it introduces noise to the input incrementally, akin to a forward process. Secondly, it learns to generate new samples by progressively removing the noise from a sample noise vector, resembling a reverse process. During the forward process, Gaussian noise is incrementally added to the initial input sample $x^0$ over $T$ steps. Mathematically, this can be represented as:
\begin{equation} \begin{aligned}
q(x^1,\cdots,x^T|x^0) = \prod_{t=1}^T q(x^t|x^{t-1}),
\label{equ:markovChain}
\end{aligned} \end{equation}
\begin{equation} \begin{aligned}
q(x^t|x^{t-1}) = {\mathcal{N}}(x^t; \sqrt{1-\beta_t}x^{t-1}, \beta_tI),
\label{equ:markovChain2}
\end{aligned} \end{equation}
where $\beta_t$ is a small positive constant. The forward process is parameterized as a Markov chain, as the values of $x^t$ solely depend on $x^{t-1}$. The final step, $x^T$, is fully corrupted and becomes random noise. Its distribution can be expressed in closed form as:
\begin{equation} \begin{aligned}
q(x^t|x^0) = {\mathcal{N}}(x^t; \sqrt{\bar{\alpha_t}}x^0,(1-\bar{\alpha_t})I),
\label{equ:distributionConditioned}
\end{aligned} \end{equation}
where $\alpha_t = 1 - \beta_t$ and $\bar{\alpha_t} = \prod_{s=1}^t\alpha_t$.

During the reverse process, a machine learning model with learnable parameters $\theta$ is adopted to denoise $x^T$ and reconstruct $x^0$. This is accomplished by iteratively computing the following Gaussian transitions:
\begin{equation} \begin{aligned}
p_\theta(x^{t-1}|x^t) = {\mathcal{N}}(x^{t-1};\mu_\theta(x^t,t),\tilde{\beta}_t I).
\label{equ:reverseProcess}
\end{aligned} \end{equation}
As a result, the joint distribution can be expressed as:
\begin{equation} \begin{aligned}
p_\theta(x^0,\cdots,x^T) = p(x^T) \prod_{t=1}^T p_\theta(x^{t-1}|x^{t}).
\label{equ:markovChain3}
\end{aligned} \end{equation}
The Denoising Diffusion Probabilistic Model (DDPM)~\cite{ho2020denoising} simplifies the reverse process by adopting a fixed variance:
\begin{equation} \begin{aligned}
\mu_\theta(x^t,t) = \frac{1}{\sqrt{\alpha_t}}(x^t -
\frac{\beta_t}{\sqrt{1-\bar{\alpha}_t}} \epsilon_\theta(x^t,t)),
\label{equ:theMean}
\end{aligned} \end{equation}
which predicts the mean of $x^{t-1}$ distribution by removing the estimated Gaussian noise $\epsilon_\theta(x^t, t)$ in the $x^t$. By employing Jensen’s inequality and the speeding-up parameterization from DDPM, the reverse process can be solved by training a model to optimize the following objective function:
\begin{equation}
\min_{\theta}\mathcal{L}(\theta):=\min_{\theta}\mathbb{E}_{x^{0}\sim q(x^{0}),\epsilon\sim\mathcal{N}(0,\mathbf{I}),t}\parallel\epsilon-\epsilon_{\theta}(x^{t},t)\parallel^{2},
\end{equation}
where $x_{t}=\sqrt{\alpha_{t}}x^{0}+(1-\alpha_{t})\epsilon,$ $x^{0}$ is the complete data sample that is unaffected by diffusion process noise, and $q(x^{0})$  is its distribution. The denoising function $\epsilon_\theta$ is responsible for estimating the noise added to the corrupted input $x^t$. Once trained, given an arbitrary noise vector, a new sample can be generated by progressively denoising using $x^{t}$ and obtain a final complete sample.

\section{Method}
\label{sec:method}

\begin{figure}[!t] 
\centerline{\includegraphics[width=0.6\textwidth]{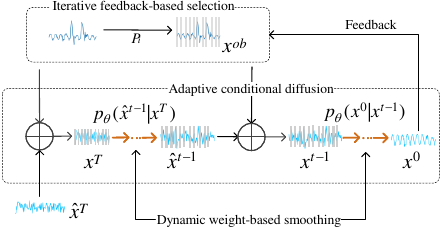}}
    \caption{The architecture of our IFAD.}
    \label{FigFramework}
\end{figure}

Our proposed \modelname~consists of three main components, as illustrated in Figure \ref{FigFramework}: (1) \textit{The iterative feedback-based point selection scheme}, which identifies and selects more normal points as observed ones through multiple rounds of iterations; (2) \textit{The adaptive conditional diffusion}, which imputes missing values using a diffusion model conditioned on the observed points with adaptive significance; and (3) \textit{The dynamic weight-based data smoothing strategy}, which dynamically updates the observed values during each reverse iteration.

\subsection{Iterative Feedback-based Point Selection}
\label{sec:selectStrategy}

In imputation-based anomaly detection methods, the selection of observed points is crucial for determining detection performance. Observed points form the basis for estimating masked values, which subsequently impact anomaly detection~\cite{chen2023imdiffusion,xiao2023imputation}. To improve detection accuracy, the selection strategy should prioritize designating more normal points as observed points. The reasoning is straightforward: when the observed dataset contains a higher proportion of normal values, the estimated values derived from these observations are more likely to align with the normal values. This alignment increases the estimation errors for anomalies, thus enhancing detection accuracy. Therefore, selecting more normal points as observed values can significantly improve detection performance. However, current selection strategies are often based on subjective observations and experience, which may choose inappropriate anomalous points as observations, resulting in suboptimal performance.

To eliminate the reliance on experience-dependent point selection, we propose an iterative feedback-based point selection scheme. This scheme uses a multi-round optimization approach to choose appropriate observed points. In the initial round, the observed points are selected randomly. In subsequent rounds, the selection is guided by the anomaly scores (feedback) calculated from the previous round, i.e., points having lower anomaly scores are more likely to be selected as observed points. Further, these anomaly scores are used as weights in the following round of detection. This iterative feedback-based selection scheme effectively mitigates the dependence on subjective experience and enhances detection performance.

Specifically, to select more normal points as observed ones, the selection scheme must adhere to two constraints: ($i$) The chosen points should have lower anomaly scores, indicating they are likely normal ones; ($ii$) The gaps between two consecutive selected points should be minimal, as larger gaps could complicate the estimation of missing values. Based on these two constraints, we evaluate each point to calculate its probability of being selected as an observed point. For the $i$-th point, its probability is computed as follows:
\begin{equation} \begin{aligned}
P_i = \frac{d_i-({AS(c_i)}-{AS(c_{\text{avg}}})*d_i}{{AS(c_i)}},
\label{equ:selectProb}
\end{aligned} \end{equation}
where $d_i$ refers to the distance between  point $i$ and the last selected observed point,  $AS(c_i)$ is the abnormal score of the $i$-th point obtained from the previous round detection. $AS(c_{\text{avg})}$ denotes the average abnormal scores of all the points:
\begin{equation} \begin{aligned}
AS(c_{\text{avg}}) = \frac{1}{H-1} \sum_{j=1}^{H-1} {AS(c_j)},
\end{aligned} \end{equation}
where $H$ denote the total number of points.

$P_i$ denotes the probability that point $i$ will be selected as an observed point. We can choose a specific proportion of points to be observed, such as the top 10\% with the highest probabilities. This probability increases with the distance from the last selected point and decreases with the anomaly score. Using this method, points that have lower anomaly scores and are further apart from the previously selected points are more likely to be chosen as observed points for estimating the masked values.

\subsection{Adaptive Conditional Diffusion}
\label{sec:normDiffusion}

Based on the observed points, we utilize DDPM~\cite{ho2020denoising} as the underlying imputation framework to estimate the missing values. We treat these observed points as conditions applied to the reverse diffusion process of DDPM to achieve accurate estimations. Unlike traditional diffusion models that treat all conditions equally during the reverse diffusion process, we assign adaptive factors to the conditions (i.e., observed points) to adjust their significance. Points with lower anomaly scores are given higher factors. Below, we first calculate the factors of the observed points and then introduce conditional diffusion models incorporating these adaptive factors.

\noindent\textbf{Factor Computation.}
We calculate the factors of the observed points based on their anomaly scores from the previous round, where lower anomaly scores correspond to higher factors. This approach is grounded in the idea that a lower anomaly score indicates a higher likelihood of the point being normal. Normal points should have a greater influence during the diffusion process to ensure that the estimated values (inferred based on the observed points) are more likely to align with normal values. This strategy can result in larger estimation errors for anomalies, thus enhancing detection performance. It is important to note that, in the first round, we assume all observed points have equal factors.

Specifically, supposing $AS^{l-1}(c_i)$ denotes the anomaly score of the $i$-th point from the previous (e.g., \textit{(l-1)}-th) round, the factor $w^l(c_i)$ is computed as follows:
\begin{equation}
\label{equ:weightPoint}
w^l(c_i)=e^{-\alpha\cdot AS^{l-1}(c_i)},
\end{equation}
where $\alpha$ is a hyperparameter that controls the influence of the anomaly score on the factors. A smaller anomaly score $AS^{l-1}(c_i)$ indicates a higher likelihood of the point being normal. Therefore, such points are assigned higher factors for estimating missing values. Conversely, a larger anomaly score $AS^{l-1}(c_i)$ leads to a lower factor.

\noindent\textbf{Conditional Diffusion.}
With the observed points $x^{ob}$ and the adaptive factors $w^l(c_i)$, we construct a conditional diffusion model to estimate the missing values based on these adjusted observations. Specifically, we first combine the resized $x^{ob}$ with the initial state $\hat{x}^T \in \mathcal{N}(0, I)$ to create the input for the diffusion model. The combination is as follows:
\begin{equation} 
\begin{aligned}
{x}^T= \kappa \cdot g(x^{ob}) + (1-\kappa) \cdot \hat{x}^T 
\label{equ:observationNoiseCombine}
\end{aligned} 
\end{equation}
where $g(\cdot)$ is a bicubic interpolation function and $\kappa$ is a hyper parameter to adjust the importance of the two parts.

Then, we impose the condition on the reverse diffusion iteration. Based on the principles of the Markov chain, the conditional reverse diffusion process seeks to predict $\hat{x}^{t-1}$ using $x^t$ and $x^{ob}$. By incorporating the condition $x^{ob}$ with factor $w^l(c_i)$, the reverse process of DDPM is transformed as follows:
\begin{equation} 
\begin{aligned}
p_\theta \Big(\hat{x}^{t-1} \lvert {x}^t, x^{ob}, w^l(c_i)\Big) = \mathcal{N}\Big(\hat{x}^{t-1} ; \mu_\theta({x}^t, w^l(c_i) \cdot x^{ob},t), \tilde{\beta}_t\textbf{I}\Big),
\label{equ:unReplaceDiffusionP}
\end{aligned} 
\end{equation}
where $\mu_\theta({x}^t, w^l(c_i) \cdot x^{ob},t)$ is the estimated mean of the conditional reverse process, and $\tilde{\beta}_t$  is a fixed constant. The reverse process starts with a Gaussian noise $\hat{x}^T$, and generates a clean sample  $x^0$ by sampling reverse steps $p_\theta(\hat{x}^{t-1} \lvert {x}^t, w^l(c_i) \cdot x^{ob})$.

To parameterize $\mu_\theta({x}^t, w^l(c_i) \cdot x^{ob},t)$, we train a neural denoising model $f_\theta({x}^t, w^l(c_i) \cdot x^{ob},t)$ to predict the noise vector $\epsilon$. The objective is defined as follows:
\begin{equation} 
\begin{aligned}
\mathbb{E}_{x^{ob}}\mathbb{E}_{(\epsilon,t)} \left[\|  f_\theta({x}^{t}, w^l(c_i) \cdot x^{ob},t) - \epsilon \|^2_2  \right],
\label{equ:unReplacecondDiffLoss}
\end{aligned} 
\end{equation}
and $\mu_\theta({x}^t, w^l(c_i) \cdot x^{ob},t)$ can be derived from $f_\theta({x}^{t}, w^l(c_i) \cdot x^{ob},t)$:
\begin{equation} 
\begin{aligned}
\mu_\theta({x}^t, w^l(c_i) \cdot x^{ob},t) = \frac{1}{\sqrt{a_t}} \left({x}^t - \frac{1-a_t}{\sqrt{1-\overline{a}_t}} f_\theta({x}^{t}, w^l(c_i) \cdot x^{ob},t)  \right).
\label{equ:UnReplaceMuDerive}
\end{aligned} 
\end{equation}
Consequently, the generative (reverse diffusion) process is:
\begin{equation}
\begin{split}
    \hat{x}^{t-1}= \frac{1}{\sqrt{\alpha_t}}\left({x}^{t}-\frac{1-\alpha_t}{\sqrt{1-\bar{\alpha}_t}}f_\theta({x}^{t}, w^l(c_i) \cdot x^{ob},t)\right)+ \sqrt{\tilde{\beta}_t} \textbf{z}.
\end{split}
\label{equ:observationConReverseProcess}
\end{equation}
where $\textbf{z} \sim N(0,\textbf{I})$, implying that each generation step is stochastic. This generative process iteratively refines the distribution until reaching a clean sample $x^0$.

\subsection{Dynamic Weight-based Data Smoothing}
\label{sec:replaceObservation}

In the previous section, the observed points are used as conditions injected into the denoising network for estimating missing values. However, this straightforward injection approach may lead to the deviation problem: after several iterations, the generated values for the observed points could drift away from their actual values. A simple solution would be to replace the generated values with the real observed values after each reverse diffusion step. However, this could cause discrepancies (disharmony boundaries) between the replaced values and adjacent values that are not replaced, which might negatively affect the results in subsequent reverse iterations. To address this, we propose a method that combines the real observed values with the generated ones to update the observed points after each reverse diffusion. As the iterations proceed, the deviation between the real observed values and adjacent generated values decreases. Therefore, we gradually increase the weight assigned to the real observed values. This approach ensures that the generated values remain consistent with their neighboring data while preserving the information contained in the observed values.

Specifically, we propose a novel dynamic weight-based data smoothing strategy to update the real values using dynamic weights, where smaller timestamps ($t$) correspond to larger weights. In particular, we introduce a monotonic function $h(\cdot)$ to dynamically adjust the update weights of the observations $x^{ob}$. The function $h(\cdot)$ has a range from 0 to 1 and is derived using the exponential decay equation:
\begin{equation} \begin{aligned}
 h(t-1) =  N_0 e^{-\lambda (t-1)},
\label{equ:decearsing}
\end{aligned} \end{equation}
where $\lambda$ is a hyper-parameter that represents the exponential decay constant, and $N_0$ is the initial quantity. The motivation behind this approach is that, as the timestamp $t$ decreases and reverse sampling progresses, the generated values of observed points should increasingly approximate the real observed values. Consequently, the weight $h(\cdot)$ should become larger to ensure consistency between the generated values and the observed ones.

Considering both the anomaly scores $\mathbf{W}^l = \{w^l(c_1), \cdots, w^l(c_i), \cdots,  w^l(c_N)\}$  and the weight function $h(\cdot)$, we combine the observed values into the generative ones to produce $x^{t-1}$:
\begin{equation}
\begin{aligned}
{x}^{t-1} = & s \odot \bigg(\Big(1- \mathbf{W}^1  h(t-1)\Big) \hat{x}^{t-1}  + \mathbf{W}^1  h(t-1) x^{ob}\bigg) 
+ (1- s)  \odot \hat{x}^{t-1},
\label{equ:observationReverseDiffusion}
\end{aligned}  
\end{equation}
where $s$ is a binary sequence representing which data points are observed (e.g., 011000 indicates that the second and third points are observed, while the rest are masked). In this context, $s \odot (\cdot)$ and $(1-s) \odot \hat{x}^{t-1}$ refer to the values of observed points and masked points, respectively. The weight-varying strategy offers several attractive properties: (1) As $t$ decreases from $T$ to 0, $h(\cdot)$ increases in value, meaning the condition factor has little to no effect on the initial state of the diffusion process but a significant effect in later iterations. This helps generate values with less deviation and distortion. (2) Due to the continuous nature of the exponential function, deviations are gently and gradually corrected, ensuring smooth transitions.

In summary, the estimation process begins with Gaussian noise $\hat{x}^T$ and iteratively refines it to generate a clean sample $x^0$, following the sequence $\hat{x}^T \rightarrow {x}^T \cdots \rightarrow \hat{x}^{t-1} \rightarrow {x}^{t-1} \rightarrow \cdots \rightarrow x^0$. At each reverse step $t \in \{0:T\}$, we first generate the noisy candidate $\hat{x}^{t-1}$ using Eq. \eqref{equ:observationConReverseProcess}. Next, we apply Eq. \eqref{equ:observationReverseDiffusion} to explicitly impose conditions on $\hat{x}^{t-1}$ to obtain ${x}^{t-1}$. Finally, the masked values are estimated by transforming the Gaussian noise ${x}^T$ into a clean sample $x^0$, conditioned on the observed points $x^{ob}$.

\subsection{Detection Criterion}
\label{sec:Criterion}

For anomaly detection, we compare the anomaly score with a given threshold to determine anomalies. For a testing point, its anomaly score is computed based on the estimation error:
\begin{equation} \begin{aligned}
AS(c_i) = \sum_{k=1}^d \Vert c_i^k - \hat{c}_i^k  \Vert^2,
\end{aligned} \end{equation}
where $c_i$ and  $\hat{c}_i$ are the real value and estimated value, respectively, and $d$ refers to the dimension of multivariate time series.

Similar to the previous works~\cite{zhang2021unsupervised}, we obtain the threshold based on the training data. Given the training data $\mathcal{X} = \{c_1, c_2, ..., c_N\}$, the corresponding decision threshold $\mathcal{T}$ is:
\begin{equation} \begin{aligned}
\mathcal{T} = \frac{1}{N} \sum_{i=1}^N \ell(c_i) + \sqrt{\frac{1}{N} \sum_{k=1}^N \left(\ell(c_i) - \ell_\text{avg} \right)^2},
\label{equ:threshold}
\end{aligned} \end{equation}
where $\ell(c_i)$ refers to the sum of loss function for $c_i$, and $\ell_\text{avg}$ denotes the average value. A testing sample is considered to be abnormal if $AS(c_i) > \mathcal{T}$, or normal otherwise.

\subsection{Complexity Analysis}
\label{sec:complexity}

The primary computational overhead of our framework arises from two core components: the iterative feedback-based point selection and the adaptive conditional diffusion. In the first round of the iterative feedback-based point selection, randomly selecting observed points incurs a linear time complexity of $O(N)$, where $N$ denotes the length of the time series. In subsequent rounds, computing nearest neighbors within the observed set and ranking candidate points across the sequence incurs a time complexity of $O(N \log N)$. For the adaptive conditional diffusion, each feedback iteration performs $T$ reverse diffusion steps. Each step includes: factor computation over the observed points with a cost of $O(rN)$, interpolation across the full sequence with a cost of $O(N)$, and a denoising operation with a cost of $O(F + N d)$. The total cost per feedback iteration is therefore $O(TF + TNd)$, where $d$ is the dimensionality per timestamp, $F$ is the cost of a single forward pass through the denoising network on an $N \times d$ input, and $T$ is the number of reverse diffusion steps. Overall, for each feedback iteration ($l \geq 2$), the dominant computational cost is $O(N \log N + TF + TNd)$. Including the first round, the total time complexity over all $I$ feedback iterations is $O\left(I(TF + TNd + N \log N)\right)$, where $I$ denotes the number of iterations.

\section{Experimental Evaluation}
\label{sec:experiment}

In this section, we evaluate the efficacy of our model in terms of anomaly detection performance, ablation study, and the role of iteration number and parameter sensitivity.

\begin{table*}[t]
\small
\caption{Descriptive statistics of datasets}
\label{table:datasets}
\centering
\setlength{\tabcolsep}{1mm}{
\begin{tabular}{ccccc}
\toprule
  Datasets    &\ Applications  & \# dimension  & \# point   & \ anomaly(\%)  \\
\midrule
  MSL         & Space          & 55            & 132,046    & 10.5\%  \\
  SWaT        & Water          & 51            & 944,919    & 12.1\% \\
  PSM         & Server         & 25            & 220,322    & 27.8\%  \\
  SMAP        & Space          & 25            & 562,800    & 12.8\%  \\
  SMD         & Server         & 38            & 1,416,825  & 4.2\% \\
  GCP         & Server         & 19            & 777,480    & 12.75\% \\
  WADI        & Water          & 127           & 136,070    & 5.99\% \\
\bottomrule
\end{tabular}}
\end{table*}

\begin{table*}[t]
\centering
\scriptsize
\caption{Performance comparison results.}
\label{tab:detectResults}%
\resizebox{\textwidth}{!}{
\begin{tabular}{lccccccccccccccc}
\toprule
\textbf{Dataset} & \multicolumn{2}{c}{MSL} & \multicolumn{2}{c}{SWaT} & \multicolumn{2}{c}{PSM} & \multicolumn{2}{c}{SMAP} & \multicolumn{2}{c}{SMD} & \multicolumn{2}{c}{GCP} & \multicolumn{2}{c}{WADI} \\
\cmidrule(lr){2-3} \cmidrule(lr){4-5} \cmidrule(lr){6-7} \cmidrule(lr){8-9} \cmidrule(lr){10-11} \cmidrule(lr){12-13} \cmidrule(lr){14-15}
& \footnotesize{Pre} & \footnotesize{Rec} & \footnotesize{Pre} & \footnotesize{Rec} & \footnotesize{Pre} & \footnotesize{Rec} & \footnotesize{Pre} & \footnotesize{Rec} & \footnotesize{Pre} & \footnotesize{Rec} & \footnotesize{Pre} & \footnotesize{Rec} & \footnotesize{Pre} & \footnotesize{Rec} \\
\midrule
DAGMM & 89.60 & 63.93 & 89.92 & 57.84 & 93.49 & 70.03 & 86.45 & 56.73 & 67.30 & 49.89 & 33.39 & 84.72 & 54.44 & 26.99 \\
MPPCACD & 81.42 & 61.31 & 82.52 & 68.29 & 76.26 & 78.35 & 88.61 & 75.84 & 71.20 & 79.28 & 41.24 & 86.70 & 24.36 & 67.32 \\
LOF & 47.72 & 85.25 & 72.15 & 65.43 & 57.89 & 90.49 & 58.93 & 56.33 & 56.34 & 39.86 & 31.12 & 77.50 & 17.32 & 56.24 \\
\midrule
ITAD & 69.44 & 84.09 & 63.13 & 52.08 & 72.80 & 64.02 & 82.42 & 66.89 & 86.22 & 73.71 & 68.64 & 78.23 & 34.29 & 59.67 \\
THOC & 88.45 & 90.97 & 83.94 & 86.36 & 88.14 & 90.99 & 92.06 & 89.34 & 79.76 & 90.95 & 73.12 & 80.15 & 19.89 & 82.96 \\
DeepSVDD & 91.92 & 76.63 & 80.42 & 84.45 & 95.41 & 86.49 & 89.93 & 56.02 & 78.54 & 79.67 & 72.91 & 89.22 & 27.82 & 73.18 \\
\midrule
CL-MPPCA & 73.72 & 88.55 & 76.78 & 81.51 & 56.03 & \textbf{99.93} & 86.13 & 63.17 & 82.35 & 76.07 & 67.42 & 82.38 & 19.89 & 28.17 \\
LSTM & 85.44 & 82.51 & 86.15 & 83.26 & 76.93 & 89.63 & 89.42 & 78.14 & 78.56 & 85.27 & 68.21 & 78.69 & 32.12 & 31.12 \\
\midrule
LSTM-VAE & 85.49 & 79.94 & 76.00 & 89.50 & 73.62 & 89.92 & 92.20 & 67.75 & 75.76 & 90.08 & 71.64 & 80.76 & 46.32 & 32.20 \\
BeatGAN & 89.75 & 85.42 & 64.01 & 87.46 & 90.30 & 93.84 & 92.38 & 55.85 & 72.90 & 84.09 & \textbf{98.65} & 96.33 & 39.93 & 82.96 \\
OmniAnomaly & 89.02 & 86.37 & 81.42 & 84.30 & 88.39 & 74.46 & 92.49 & 81.99 & 83.68 & 86.82 & 95.72 & 97.96 & 26.52 & \textbf{97.99} \\
InterFusion & 81.28 & 92.70 & 80.59 & 85.58 & 83.61 & 83.45 & 89.77 & 88.52 & 87.02 & 85.43 & 79.38 & 96.72 & 80.26 & 30.38 \\
ATransformer & 92.09 & 95.15 & 91.55 & 96.73 & 96.91 & 98.90 & 94.13 & \textbf{99.40} & 89.40 & 95.45 & 84.27 & 98.68 & \textbf{80.36} & 53.59 \\
\midrule
DiffAD & 92.97 & 95.44 & 98.44 & 96.90 & 97.00 & 98.92 & 96.52 & 97.38 & 90.01 & 95.67 & 93.27 & 96.72 & 54.31 & 76.93 \\
ImDiffusion & 89.30 & 86.38 & 89.88 & 84.65 & 98.11 & 97.53 & 87.71 & 96.18 & 95.20 & 95.09 & 97.71 & 98.25 & 51.54 & 78.21 \\
\midrule
\textbf{IFAD} & \textbf{94.33} & \textbf{95.86} & \textbf{98.67} & \textbf{97.33} & \textbf{98.12} & 99.04 & \textbf{97.19} & 97.74 & \textbf{96.24} & \textbf{96.32} & 98.45 & \textbf{98.78} & 64.57 & 74.32 \\
\midrule
\midrule
\textbf{Dataset} & \multicolumn{2}{c}{MSL} & \multicolumn{2}{c}{SWaT} & \multicolumn{2}{c}{PSM} & \multicolumn{2}{c}{SMAP} & \multicolumn{2}{c}{SMD} & \multicolumn{2}{c}{GCP} & \multicolumn{2}{c}{WADI} \\
\cmidrule(lr){2-3} \cmidrule(lr){4-5} \cmidrule(lr){6-7} \cmidrule(lr){8-9} \cmidrule(lr){10-11} \cmidrule(lr){12-13} \cmidrule(lr){14-15}
&
\footnotesize{$\text{F1}_\text{PA}$} & \footnotesize{F1} & \footnotesize{$\text{F1}_\text{PA}$} & \footnotesize{F1} & \footnotesize{$\text{F1}_\text{PA}$} & \footnotesize{F1} & \footnotesize{$\text{F1}_\text{PA}$} & \footnotesize{F1} & \footnotesize{$\text{F1}_\text{PA}$} & \footnotesize{F1} & \footnotesize{$\text{F1}_\text{PA}$} & \footnotesize{F1} & \footnotesize{$\text{F1}_\text{PA}$} & \footnotesize{F1} \\
\midrule
DAGMM & 74.62 & 19.90 & 70.40 & 55.00 & 80.08 & 48.30 & 68.51 & 33.30 & 57.30 & 23.80 & 47.90 & 21.42 & 36.09 & 12.10 \\
MPPCACD & 69.95 & 20.26 & 74.73 & 24.32 & 77.29 & 27.31 & 81.73 & 19.57 & 75.02 & 17.68 & 55.89 & 35.63 & 35.77 & 11.26 \\
LOF & 61.18 & 23.07 & 68.62 & 21.34 & 70.61 & 33.78 & 57.60 & 22.28 & 46.68 & 23.31 & 44.41 & 29.32 & 26.48 & 12.42 \\
\midrule
ITAD & 76.07 & 17.42 & 57.08 & 22.56 & 68.13 & 26.87 & 73.85 & 16.82 & 79.48 & 19.84 & 73.12 & 8.31 & 43.55 & 14.40 \\
THOC & 89.69 & 25.28 & 85.13 & 29.24 & 89.54 & 32.00 & 90.68 & 17.06 & 84.99 & 24.50 & 76.47 & 17.21 & 32.09 & 14.34 \\
DeepSVDD & 83.58 & 32.51 & 82.39 & 59.60 & 90.73 & 51.21 & 69.04 & 31.41 & 79.10 & 36.27 & 80.24 & 33.93 & 40.31 & 22.84 \\
\midrule
CL-MPPCA & 80.45 & 17.67 & 79.07 & 43.20 & 71.81 & 37.23 & 72.88 & 27.30 & 79.08 & 29.38 & 74.15 & 31.35 & 23.32 & 12.87 \\
LSTM & 83.94 & 34.56 & 84.68 & 58.42 & 82.81 & 42.31 & 83.38 & 24.41 & 81.79 & 34.58 & 73.08 & 30.80 & 31.61 & 15.77 \\
\midrule
LSTM-VAE & 82.62 & 31.23 & 82.20 & 69.50 & 80.96 & 45.50 & 78.10 & 25.66 & 82.30 & 43.50 & 75.93 & 31.97 & 37.99 & 22.70 \\
BeatGAN & 87.53 & 24.63 & 73.92 & 46.32 & 92.04 & 41.27 & 69.61 & 28.20 & 78.10 & 29.81 & 97.48 & 40.94 & 53.91 & 24.12 \\
OmniAnomaly & 87.67 & 29.72 & 82.83 & 66.20 & 80.83 & 45.20 & 86.92 & 22.70 & 85.22 & 47.40 & 96.83 & 37.67 & 41.74 & 22.30 \\
InterFusion & 86.62 & 24.34 & 83.01 & 32.89 & 83.52 & 53.12 & 89.14 & 23.51 & 86.22 & 33.82 & 87.20 & 28.86 & 44.08 & 11.96 \\
ATransformer & 93.59 & 32.67 & 94.07 & 73.26 & 97.89 & 43.40 & 96.69 & 23.79 & 92.33 & 30.43 & 90.91 & 22.67 & 64.30 & 11.30 \\
\midrule
DiffAD & 94.19 & 39.89 & 97.66 & 70.36 & 97.95 & 62.32 & 96.95 & 31.77 & 92.75 & 48.98 & 94.96 & 39.89 & 63.67 & 27.89 \\
ImDiffusion & 87.82 & 42.63 & 87.19 & 68.24 & 97.81 & 60.24 & 91.75 & 36.35 & 95.14 & 41.33 & 97.98 & 41.15 & 62.13 & 25.75 \\
\midrule
\textbf{IFAD} & \textbf{95.09} & \textbf{48.20} & \textbf{98.00} & \textbf{76.82} & \textbf{98.58} & \textbf{65.32} & \textbf{97.46} & \textbf{42.73} & \textbf{96.28} & \textbf{53.69} & \textbf{98.61} & \textbf{45.42} & \textbf{69.10} & \textbf{31.91} \\
\bottomrule
\end{tabular}
}
\end{table*}

\subsection{Experimental Settings}
\label{sec:experiSet}

\noindent\textbf{Datasets.}
We evaluate the effectiveness of our \modelname~on the widely used benchmarks for time series anomaly detection, as shown in Table~\ref{table:datasets}. (1) SWaT (Secure Water Treatment) is obtained from 51 sensors of the critical infrastructure system under continuous operations~\cite{mathur2016swat}. (2) PSM (Pooled Server Metrics) is collected internally from multiple application server nodes at eBay~\cite{abdulaal2021practical}. (3) SMD (Server Machine Dataset) is a 5-week-long dataset collected from a large Internet company~\cite{su2019robust}. Both (4) MSL (Mars Science Laboratory rover) and (5) SMAP (Soil Moisture Active Passive satellite) are public datasets from NASA, which contain the telemetry anomaly data derived from the Incident Surprise Anomaly reports of spacecraft monitoring systems~\cite{hundman2018detecting}.
(6) GCP is composed of two sub-datasets, which are collected from 30 service systems of a content platform over two different seven-week long periods~\cite{chen2023imdiffusion}. (7) WADI is an extension of the SWaT dataset with a larger number of water pipelines, storage, and treatment systems, representing a more complete and realistic water treatment dataset~\cite{garg2021evaluation}.

\noindent\textbf{Baselines}.
We compare our model with the various baselines for comprehensive evaluations. (1) The density estimation methods (e.g., DAGMM~\cite{zong2018deep}, MPPCACD~\cite{yairi2017data}, and LOF~\cite{breunig2000lof}) which evaluate the density of time series data to detect anomalies; (2) The clustering-based approaches (e.g., ITAD~\cite{shin2020itad}, THOC~\cite{shen2020timeseries}, and Deep-SVDD ~\cite{ruff2018deep}) which divide data sequences into clusters and identify anomalies by comparing their distance from clusters; (4) The prediction-based models (e.g., CL-MPPCA~\cite{tariq2019detecting}, and LSTM ~\cite{hundman2018detecting}) which learn a predictive model to forecast values in a number of time steps based on values in the current context window and identify anomalies according to the prediction errors; (4) The reconstruction-based methods (e.g., AutoEncoder~\cite{shi2015convolutional}, LSTM-VAE~\cite{park2018multimodal}, OmniAnomaly~\cite{su2019robust}, BeatGAN~\cite{zhou2019beatgan}, InterFusion~\cite{li2021multivariate}, and  ATransformerr~\cite{xu2022anomaly}) which build models to understand the normal behavior by encoding subsequences of a normal training time series in a latent space, and determine anomalies according to reconstruction errors. (5) The imputation-based models (e.g., DiffAD~\cite{xiao2023imputation} and ImDiffusion~\cite{chen2023imdiffusion}) which construct imputation methods to estimate masked values and identify anomalies based on estimation errors.

\noindent\textbf{Experiment Setup.}
We use the Adam optimizer~\cite{kingma2014adam} with an initial learning rate of $3 \times 10^{-6}$ for model optimization, and set the batch size to 16 for SMD and 32 for the other datasets based on the validation set. We use 100 diffusion steps for the diffusion model, and empirically set $\gamma_1 = \gamma_2 = 0.9$, $\lambda = 0.003$, $N_0=1$ in Eq.(\ref{equ:decearsing}), and $\alpha = 5$ in Eq.(\ref{equ:weightPoint}). The values of different dimensions at a point are simultaneously estimated. We adopt the widely-used adjustment strategy ~\cite{xu2018unsupervised,su2019robust,shen2020timeseries}: if a time point in a certain successive abnormal segment is detected, all anomalies in this abnormal segment are considered to be correctly detected. This strategy is justified by the observation that an abnormal time point will cause an alert and further make the whole segment noticed in real-world applications~\cite{shen2020timeseries}.

\subsection{Anomaly Detection Results}
\label{sec:DetectionResults}

We report the anomaly detection results of IFAD and the baseline methods in Table~\ref{tab:detectResults}.
Here, Prec and Rec denote the precision and recall, individually, while $\text{F1}_\text{PA}$ and F1 represent the F1 scores with and without the point adjustment strategy~\cite{kim2022towards}, respectively.
Several important observations can be drawn from the table. Firstly, our proposed IFAD method consistently outperforms baseline approaches across these datasets on most evaluation metrics. 
While a few baselines such as CL-MPPCA and ATransformer show the slightly higher recall and precision than our model, their comprehensive metrics, F1 and $\text{F1}_\text{PA}$, are significantly lower. These results verify that the iterative feedback-based points selection scheme and adaptive diffusion way can efficiently strengthen detection performance.

Secondly, ATransformer, a method specifically designed with Transformers for anomaly detection, highlights the potential of advanced deep learning techniques like Transformers in improving the performance of time series anomaly detection. However, our IFAD model achieves superior performance to ATransfomer by integrating a diffusion model-based imputation technique, thus validating the effectiveness of our proposed adaptive diffusion model in anomaly detection.
Third, imputation-based diffusion models such as DiffAD and ImDiffusion also show strong performance, validating the effectiveness of diffusion techniques for time series anomaly detection. Nevertheless, IFAD consistently outperforms both, 
demonstrating the advantage of our iterative feedback-based point selection and dynamic weight-based data smoothing strategy in handling complex multivariate temporal patterns.
In addition, we calculate the runtime of our model, showing that its speed is competitive with existing methods and is well-suited for large-scale datasets.

\subsection{Ablation Study}
\label{sec:ablationStudy}

Next, we evaluate the role of the important components in IFAD: the iterative feedback-based point selection scheme, the adaptive conditional diffusion and the dynamic weight-based data smoothing strategy. We mainly investigate the following variants: (1) \emph{IFAD-Base} is the basic diffusion model conditioned on a randomly selected points without our designed three components. (2) \emph{IFAD-Adaptive} is the model with adaptive conditional diffusion. (3) \emph{IFAD-Dynamic} is the model with the dynamic weight-based data smoothing strategy. (4) \emph{IFAD-Iterative} is the model with the iterative feedback-based point selection scheme.

\begin{figure*}[htbp]
\centering
\includegraphics[width=0.95\textwidth]{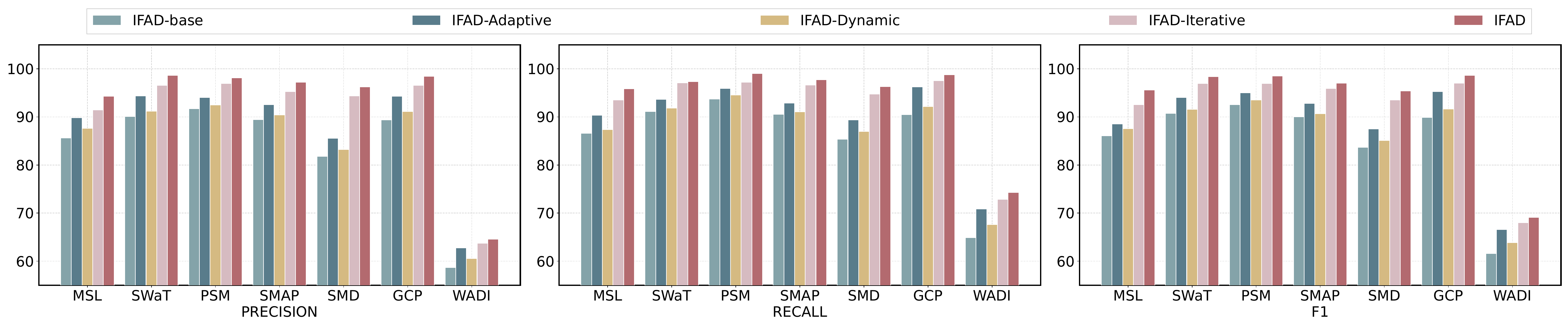}
\vspace{-0.2cm}
\caption{The role of different components}
\vspace{-0.3cm}
\label{fig:Ablation}
\end{figure*}

The comparison results depicted in the Figure~\ref{fig:Ablation} reveals that the incorporation of adaptive weights for the conditions in \emph{IFAD-Adaptive} yields significant improvements in detection accuracy. This underscores the effectiveness of considering observation points associated with different weights, as they play distinct roles in the diffusion model. Moreover, \emph{IFAD-Dynamic} yields superior results compared to \emph{IFAD-Base}. This suggests that introducing observed point update can indeed reduce the deviation of observed points and smooth the data boundaries, enhancing anomaly detection performance. In addition, the substantial improvement of \emph{IFAD-Iterative} over \emph{IFAD-Base} emphasizes the critical importance of selecting the proper observed points as conditions. In addition, to further validate the effectiveness of these components, we incorporate the two transferable modules, iterative feedback-based point selection and dynamic weight-based data smoothing, into ImDiffusion. The results demonstrate consistent performance gains, further confirming that these modules are critical contributors to the superior performance of IFAD.

\subsection{Role of Iteration Number}
\label{sec:SelectStrategy}
To reduce the experience dependence, we present the iterative feedback-based point selection scheme, which intends to select more normal values as observed ones through multiple iterations. To evaluate its efficacy, we investigate the detection performance when the iteration number varies.

\begin{figure*}[h]
\centering
\includegraphics[width=0.85\textwidth]{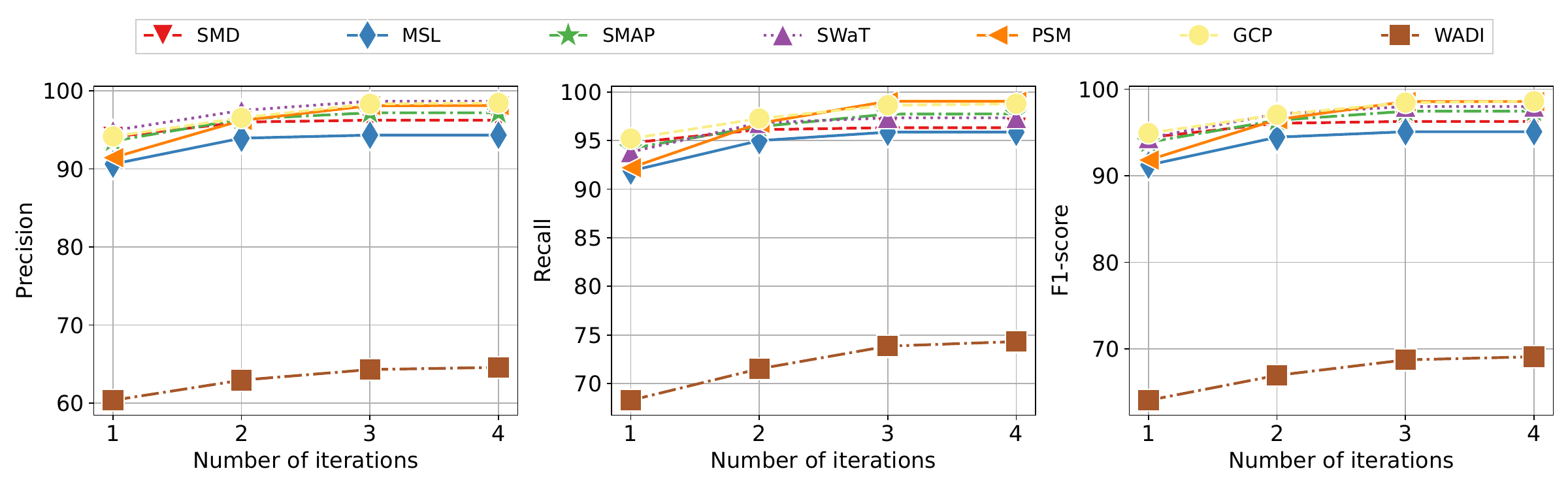}
\caption{Detection performance with varying iteration number.}
\label{fig:Iteration}
\end{figure*}

Figure~\ref{fig:Iteration} presents the results across seven datasets with different iteration counts. As shown, the accuracy significantly improves on all datasets as the number of iterations increases, indicating that the selection strategy may successfully identify more appropriate (normal) data as observed points through iterative refinement, and further advocate detection performance. Notably, the SMD dataset shows a slightly different trend: it achieves optimal performance after the second iteration, while the other datasets reach their peak performance after the third iteration. This difference may be attributed to the fact that the SMD dataset has a relatively lower proportion of anomalies, meaning fewer iterations are sufficient to select suitable normal points for observation. In contrast, the other datasets contain a higher proportion of anomalies and therefore need more iterations for optimal detection performance. Importantly, after two iterations for SMD and three for the other datasets, performance stabilizes, suggesting that additional iterations are unnecessary for further improvement.


\subsection{Parameter Sensitivity}
\label{sec:HyperParameter}

\begin{figure*}[h]
\centering
\vspace{-0.3cm}
\includegraphics[width=\textwidth]{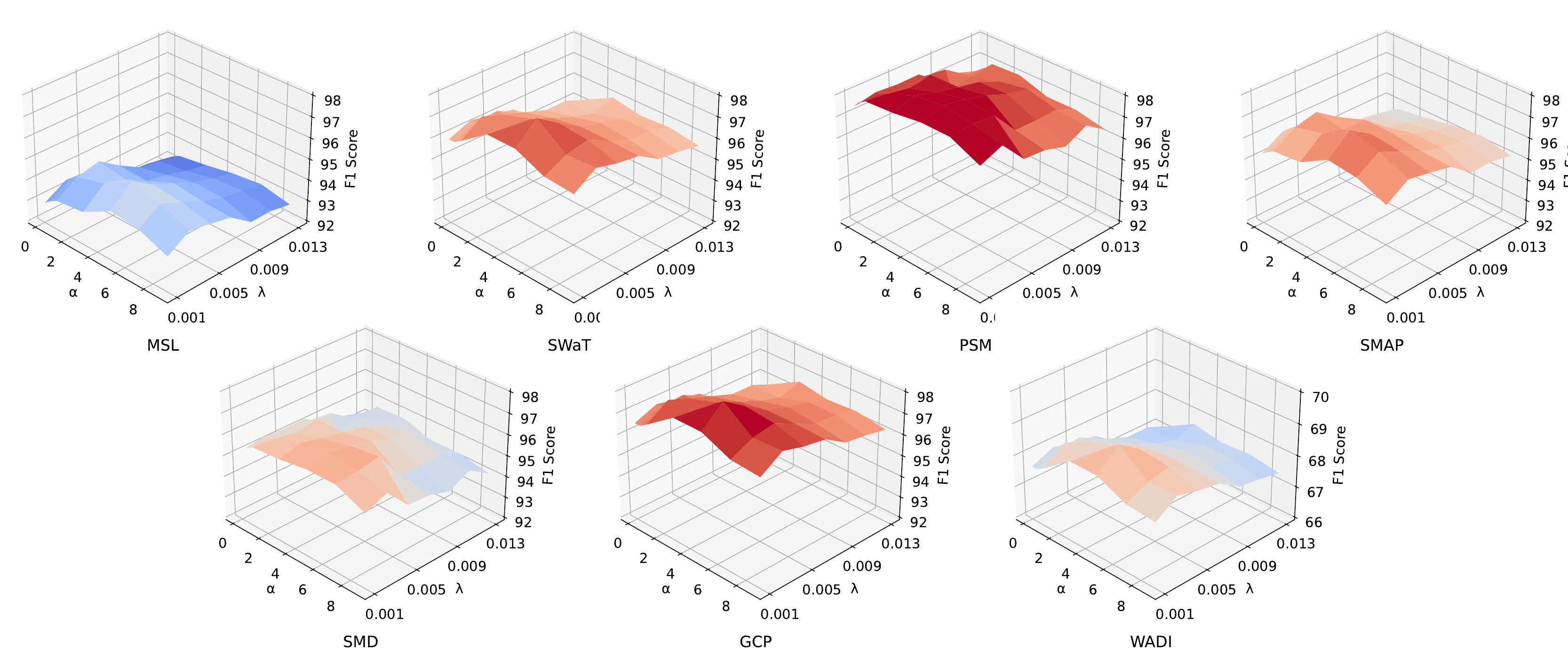}
\vspace{-0.2cm}
\caption{Sensitivity analyses of the parameters $\lambda$ and $\alpha$.}
\vspace{-0.5cm}
\label{fig:HyperParameter}
\end{figure*}

In this section, we analyze the sensitivity of two key parameters, $\alpha$ in Equation \ref{equ:weightPoint} and $\lambda$ in Equation \ref{equ:decearsing}, with the results presented in Figure~\ref{fig:HyperParameter}. The parameter $\alpha$ controls the degree to which anomaly scores influence the weights. We observe that detection performance improves as $\alpha$ increases from 1 to 5, but performance declines when $\alpha$ becomes too large. This drop can be attributed to the fact that a large $\alpha$ causes the weights to approach the minimum value of 0, rendering weight adjustments ineffective. As for $\lambda$, it governs the rate of weight changes, which directly affects the quality of the generated data. As illustrated, $\lambda$ also influences estimation performance. As $\lambda$ increases, performance initially improves but then declines. This may be because an excessively large or small $\lambda$ results in improper updates. This may cause the generated values to become inconsistent with the original data, and thus degrade overall performance.

\section{Related Work}
\label{sec:relate}

In this section, we review the related work in terms of \textit{time series anomaly detection} and \textit{time series imputation}.

\subsection{Time Series Anomaly Detection}
Time series anomaly detection is an important problem that has received significant attention from both the industrial and research communities~\cite{pang2021deep,lai2021revisiting}. 
Various detection models have been proposed and achieved considerable success. Some of these models leverage labeled data as supervision signals to identify anomalies~\cite{xu2024calibrated,huang2022semi}. However, due to the difficulty of collecting anomalous labels, a greater emphasis has been placed on unsupervised approaches~\cite{mejri2024unsupervised,xu2023fascinating}, which fall into three groups: 
reconstruction-based methods~\cite{luo2024moderntcn,zhou2023one,zhang2024acvae}, prediction-based methods~\cite{liutimer,yao2022kfreqgan}, and imputation-based methods~\cite{xiao2023imputation,chen2023imdiffusion}.

\emph{Reconstruction-based methods} typically utilize an encoder-decoder architecture to reconstruct time series data and detect anomalies by analyzing reconstruction errors. The encoder compresses the time series into a latent representation, while the decoder attempts to reconstruct the original data from this latent space. Various deep learning techniques have been employed to build such models. Given that Variational Auto-Encoder (VAE) naturally includes both an encoder and a decoder, it has been widely used for constructing reconstruction models. Building on VAE, specific characteristics in various scenarios (e.g., high-dimensional and heterogeneous modalities) are considered to enhance detection performance~\cite{park2018multimodal,chandra2019regularised,xie2023anomaly,yu2024filter}. Generative Adversarial Networks (GANs), as a powerful generative model, have also been introduced to establish reconstruction-based methods~\cite{audibert2020usad}, where the adversarial learning and discriminative loss are incorporated to further improve anomaly detection~\cite{li2019mad,geiger2020tadgan,zhou2019beatgan,yu2024adversarial}. In additions, self-supervised learning, graph relational learning and data decomposition have been introduced to reconstruct time series data for anomaly detection, offering unique approaches through various modeling strategies~\cite{luo2024moderntcn,han2024self,zhang2022grelen}. 
Graph diffusion modeling has been employed to mitigate heterophilic anomaly connections through anomaly-aware graph sparsification and to enhance reconstruction fidelity by integrating diffusion learning with dynamic transformers~\cite{lan2025dig,gao2025egd}.
Also, techniques for large language models have been explored to detect anomalies in multivariate time series data~\cite{xu2022anomaly,tuli2022tranad,zhou2023one}.

Recently, diffusion models have been leveraged for anomaly detection in time series data. Known for their powerful learning capabilities, diffusion models provide a novel approach to capturing complex patterns in multivariate time series. For instance, TimeADDM~\cite{hu2024unsupervised} utilizes the diffusion model’s effective learning mechanism to capture global temporal correlations through cyclic embedding, applying a diffusion step to further enhance its learning capabilities. D3R~\cite{wang2024drift} addresses the drift problem in real-world, non-smooth environmental data by introducing dynamic decomposition diffusion reconstruction, overcoming the limitations of local sliding windows and information bottlenecks to achieve promising results. Similarly, TimeDiT~\cite{cao2024timedit} integrates a transformer architecture with a diffusion process to capture complex temporal dependencies, enabling the generation of high-quality candidate samples without presupposing a target distribution.

\emph{Prediction-based methods} utilize advanced deep learning to forecast future ones based on past values, and then use the prediction errors between the predicted values and real observations to determine anomalies. For instance, a LSTM model is designed to predict future telemetry data based on historical telemetry data~\cite{hundman2018detecting}, towards identifying spacecraft anomalies in multi-channel telemetry data. MTAD-GAT~\cite{zhao2020multivariate} combines feature-oriented Graph Attention Network (GAT) and time-oriented GAT to handle spatial dependence and temporal dependence for forecasting. KfreqGAN~\cite{yao2022kfreqgan} adopts an adversarially trained sequence predictor to predict future sequences. GDN~\cite{deng2021graph} proposes a GNN-based method to aggregate the information between sensors. Timer~\cite{liutimer} builds a unified time series dataset with a GPT-style generative pre-training objective by predicting the next point in time. It addresses the problem that deep models may encounter performance bottlenecks in real-world scenarios where data is scarce. GST-Pro~\cite{zheng2024graph} exploits a graph spatiotemporal process to identify anomalies on irregularly-sampled multivariate time series.

\emph{Imputation-based methods} first mask a number of points and then estimate the masked values according to the observed points (unmasked points). The anomalous points are identified according to estimation errors. Compared to reconstruction-based and prediction-based methods, the main advantages of imputation-based approaches are that observed points can be flexibility selected and advanced imputation techniques can be introduced for anomaly detection. In this thread, DiffAD \citep{xiao2023imputation} and ImDiffusion \citep{chen2023imdiffusion} introduce diffusion models to build imputation-based detection methods. They first select appropriate observed points and then design difusion model-based imputation method to estimate masked values. Finally, the estimation errors are computed to distinguish anomalies.

Although our IFAD is closely related to ImDiffusion \citep{chen2023imdiffusion}, which introduces a diffusion model-based imputation strategy for anomaly detection, IFAD significantly extends this line of research in three key aspects. 
First, unlike the fixed point selection strategy in ImDiffusion, which may inadvertently select anomalous points as observations, IFAD proposes an \textit{iterative feedback-based point selection mechanism} that selects more likely normal points based on anomaly scores across iterations. 
Second, IFAD introduces an \textit{adaptive conditional diffusion model}, which adjusts the influence of observed points adaptively during the reverse diffusion process, as opposed to the uniform conditioning used in ImDiffusion. 
Third, to alleviate the boundary disharmony between observed and imputed regions, IFAD incorporates a \textit{dynamic weight-based data smoothing strategy}, which continuously refines the imputed values during each denoising step. These enhancements enable IFAD to achieve more accurate and robust anomaly detection across various datasets.

\subsection{Time Series Imputation}

Time series imputation, which aims to estimate missing data based on observed values, has been the focus of extensive research. Deep learning models, known for their ability to capture temporal dependencies, have demonstrated promising results compared to traditional statistical methods~\cite{miao2022experimental}. Among deep learning approaches, Recurrent Neural Network (RNN)-based methods have garnered significant attention. These approaches utilize various RNN architectures, such as Long Short-Term Memory (LSTM) and Gated Recurrent Unit (GRU), to model time series data~\cite{che2018recurrent}. Furthermore, bidirectional RNNs have been employed for time series imputation. For example, M-RNN~\cite{yoon2018estimating} and BRITS~\cite{cao2018brits} use hidden states from both directions to interpolate missing values.

In addition, VAE-based and GAN-based approaches have emerged as effective alternatives for time series imputation, which intend to leverage generative models to produce imputed values. For instance, GP-VAE \citep{fortuin2020gp} employs a VAE architecture with a Gaussian process prior in the latent space for time series imputation. Similarly, L-VAE \citep{ramchandran2021longitudinal} integrates an additive multi-output Gaussian process prior to incorporate auxiliary covariate information. GRUI \citep{luo2018multivariate} improves the generator and discriminator components of GAN models to learn temporal patterns for incomplete time series imputation. Moreover, non-autoregressive models such as NAOMI~\cite{liu2019naomi} have been developed for spatiotemporal sequence imputation. It features a bidirectional encoder and a multi-resolution decoder to enable efficient imputation. Recent advancements in time series imputation also include the adoption of diffusion models and graph neural networks \citep{tashiro2021csdi,xiao2025boundary,cini2022filling}. These approaches highlight the expanding diversity of techniques to address missing data in time series analysis.

\section{Conclusions}
\label{sec:conclusion}

In this paper, we introduced an Iterative Feedback-based Time-series Anomaly Detection framework with adaptive diffusion, \modelname, which can reduce experience dependencies and alleviate boundary  disharmony for improved detection performance. We propose an iterative feedback-based point selection scheme that can select optimal observed points without relying on user expertise. Besides, we developed an adaptive conditional diffusion model which uses the observed points as conditions with adaptive significance to generate data resembling normal values, enhancing detection outcomes. Furthermore, we presented a dynamic weight-based data smoothing strategy that dynamically updates the observed values to smooth the boundaries between observed and masked points and refine the estimated results. Extensive experiments on multiple time series benchmarks demonstrate the superiority of \modelname~compared to state-of-the-art baselines.







\bibliographystyle{elsarticle-num} 
\bibliography{sample-base}

@article{garg2021evaluation,
  title={An evaluation of anomaly detection and diagnosis in multivariate time series},
  author={Garg, Astha and Zhang, Wenyu and Samaran, Jules and Savitha, Ramasamy and Foo, Chuan-Sheng},
  journal={IEEE Transactions on Neural Networks and Learning Systems},
  volume={33},
  number={6},
  pages={2508--2517},
  year={2021}
}

@inproceedings{kim2022towards,
  title={Towards a rigorous evaluation of time-series anomaly detection},
  author={Kim, Siwon and Choi, Kukjin and Choi, Hyun-Soo and Lee, Byunghan and Yoon, Sungroh},
  booktitle={Proceedings of the AAAI Conference on Artificial Intelligence},
  pages={7194--7201},
  year={2022}
}

@article{xiao2025boundary,
  title={Boundary-enhanced time series data imputation with long-term dependency diffusion models},
  author={Xiao, Chunjing and Jiang, Xue and Du, Xianghe and Yang, Wei and Lu, Wei and Wang, Xiaomin and Chetty, Kevin},
  journal={Knowledge-Based Systems},
  volume={310},
  pages={112917},
  year={2025}
}

@article{xue2024robust,
  title={A robust multi-scale feature extraction framework with dual memory module for multivariate time series anomaly detection},
  author={Xue, Bing and Gao, Xin and Li, Baofeng and Zhai, Feng and Lu, Jiansheng and Yu, Jiahao and Fu, Shiyuan and Xiao, Chun},
  journal={Neural Networks},
  volume={177},
  pages={106395},
  year={2024}
}

@article{yu2024filter,
  title={A filter-augmented auto-encoder with learnable normalization for robust multivariate time series anomaly detection},
  author={Yu, Jiahao and Gao, Xin and Li, Baofeng and Zhai, Feng and Lu, Jiansheng and Xue, Bing and Fu, Shiyuan and Xiao, Chun},
  journal={Neural Networks},
  volume={170},
  pages={478--493},
  year={2024},
  publisher={Elsevier}
}

@article{zhang2024acvae,
  title={ACVAE: A novel self-adversarial variational auto-encoder combined with contrast learning for time series anomaly detection},
  author={Zhang, Xiaoxia and Shi, Shang and Sun, HaiChao and Chen, Degang and Wang, Guoyin and Wu, Kesheng},
  journal={Neural Networks},
  volume={171},
  pages={383--395},
  year={2024},
  publisher={Elsevier}
}

@article{xie2023anomaly,
  title={Anomaly detection for multivariate times series through the multi-scale convolutional recurrent variational autoencoder},
  author={Xie, Tianming and Xu, Qifa and Jiang, Cuixia},
  journal={Expert Systems with Applications},
  volume={231},
  pages={120725},
  year={2023},
  publisher={Elsevier}
}

@article{miao2022experimental,
  title={An experimental survey of missing data imputation algorithms},
  author={Miao, Xiaoye and Wu, Yangyang and Chen, Lu and Gao, Yunjun and Yin, Jianwei},
  journal={IEEE Transactions on Knowledge and Data Engineering},
  volume={35},
  number={7},
  pages={6630--6650},
  year={2022},
  publisher={IEEE}
}

@article{han2024self,
  title={Self-supervised multi-transformation learning for time series anomaly detection},
  author={Han, Han and Fan, Haoyi and Huang, Xunhua and Han, Chuang},
  journal={Expert Systems with Applications},
  pages={124339},
  year={2024},
  publisher={Elsevier}
}

@article{yu2024adversarial,
  title={An adversarial contrastive autoencoder for robust multivariate time series anomaly detection},
  author={Yu, Jiahao and Gao, Xin and Zhai, Feng and Li, Baofeng and Xue, Bing and Fu, Shiyuan and Chen, Lingli and Meng, Zhihang},
  journal={Expert Systems with Applications},
  volume={245},
  pages={123010},
  year={2024},
  publisher={Elsevier}
}

@article{mejri2024unsupervised,
title = {Unsupervised anomaly detection in time-series: An extensive evaluation and analysis of state-of-the-art methods},
journal = {Expert Systems with Applications},
volume = {256},
pages = {124922},
year = {2024},
issn = {0957-4174},

author = {Nesryne Mejri and Laura Lopez-Fuentes and Kankana Roy and Pavel Chernakov and Enjie Ghorbel and Djamila Aouada},

}

@article{zamanzadeh2022deep,
author = {Zamanzadeh Darban, Zahra and Webb, Geoffrey I. and Pan, Shirui and Aggarwal, Charu and Salehi, Mahsa},
title = {Deep Learning for Time Series Anomaly Detection: A Survey},
journal = {ACM Computing Surveys},
year = {2024},
volume = {57},
number = {1},
pages = {1--42},
}

@article{zheng2024graph,
  title={Graph spatiotemporal process for multivariate time series anomaly detection with missing values},
  author={Zheng, Yu and Koh, Huan Yee and Jin, Ming and Chi, Lianhua and Wang, Haishuai and Phan, Khoa T and Chen, Yi-Ping Phoebe and Pan, Shirui and Xiang, Wei},
  journal={Information Fusion},
  volume={106},
  pages={102255},
  year={2024},
  publisher={Elsevier}
}

@article{li2023deep,
  title={Deep learning for anomaly detection in multivariate time series: Approaches, applications, and challenges},
  author={Li, Gen and Jung, Jason J},
  journal={Information Fusion},
  volume={91},
  pages={93--102},
  year={2023},
  publisher={Elsevier}
}

@ARTICLE{zhong2024adaptive,
  author={Zhong, Zhijie and Yu, Zhiwen and Fan, Ziwei and Philip Chen, C. L. and Yang, Kaixiang},
  journal={IEEE Transactions on Neural Networks and Learning Systems}, 
  title={Adaptive Memory Broad Learning System for Unsupervised Time Series Anomaly Detection}, 
  year={2025},
  volume={36},
  number={5},
  pages={8331-8345},
}

@ARTICLE{xiao2024diffusion,
  author={Xiao, Chunjing and Han, Yanhui and Yang, Wei and Hou, Yane and Shi, Fangzhan and Chetty, Kevin},
  journal={IEEE Internet of Things Journal}, 
  title={Diffusion-Model-Based Contrastive Learning for Human Activity Recognition}, 
  year={2024},
  volume={11},
  number={20},
  pages={33525-33536},
}

@ARTICLE{xiao2024counterfactual,
  author={Xiao, Chunjing and Pang, Shikang and Xu, Xovee and Li, Xuan and Trajcevski, Goce and Zhou, Fan},
  journal={IEEE Transactions on Computational Social Systems}, 
  title={Counterfactual Data Augmentation With Denoising Diffusion for Graph Anomaly Detection}, 
  year={2024},
  volume={11},
  number={6},
  pages={7555-7567},
}

@inproceedings{cini2022filling,
  title={Filling the G\_ap\_s: Multivariate Time Series Imputation by Graph Neural Networks},
  author={Cini, Andrea and Marisca, Ivan and Alippi, Cesare},
  booktitle={International Conference on Learning Representations},
  year={2022}
}

@article{tuli2022tranad,
  title={TranAD: deep transformer networks for anomaly detection in multivariate time series data},
  author={Tuli, Shreshth and Casale, Giuliano and Jennings, Nicholas R},
  journal={Proceedings of the VLDB Endowment},
  volume={15},
  number={6},
  pages={1201--1214},
  year={2022}
}

@inproceedings{dhariwal2021diffusion,
  title={Diffusion models beat gans on image synthesis},
  author={Dhariwal, Prafulla and Nichol, Alexander},
  booktitle={Advances in Neural Information Processing Systems},
  pages={8780--8794},
  year={2021}
}

@inproceedings{zhang2022grelen,
  title={GRELEN: Multivariate Time Series Anomaly Detection from the Perspective of Graph Relational Learning},
  author={Zhang, Weiqi and Zhang, Chen and Tsung, Fugee},
  booktitle={The International Joint Conference on Artificial Intelligence},
  pages={2390--2397},
  year={2022}
}

@article{schmidl2022anomaly,
  title={Anomaly detection in time series: a comprehensive evaluation},
  author={Schmidl, Sebastian and Wenig, Phillip and Papenbrock, Thorsten},
  journal={Proceedings of the VLDB Endowment},
  volume={15},
  number={9},
  pages={1779--1797},
  year={2022}
}

@inproceedings{zhang2016sequential,
  title={Sequential data cleaning: A statistical approach},
  author={Zhang, Aoqian and Song, Shaoxu and Wang, Jianmin},
  booktitle={International Conference on Management of Data},
  pages={909--924},
  year={2016}
}

@article{tran2020real,
  title={Real-time distance-based outlier detection in data streams},
  author={Tran, Luan and Mun, Min Y and Shahabi, Cyrus},
  journal={Proceedings of the VLDB Endowment},
  volume={14},
  number={2},
  pages={141--153},
  year={2020}
}

@inproceedings{xu2018unsupervised,
  title={Unsupervised anomaly detection via variational auto-encoder for seasonal kpis in web applications},
  author={Xu, Haowen and Chen, Wenxiao and Zhao, Nengwen and Li, Zeyan and Bu, Jiahao and Li, Zhihan and Liu, Ying and Zhao, Youjian and Pei, Dan and Feng, Yang and others},
  booktitle={Proceedings of the world wide web conference},
  pages={187--196},
  year={2018}
}

@inproceedings{breunig2000lof,
  title={LOF: identifying density-based local outliers},
  author={Breunig, Markus M and Kriegel, Hans-Peter and Ng, Raymond T and Sander, J{\"o}rg},
  booktitle={International Conference on Management of Data},
  pages={93--104},
  year={2000}
}

@inproceedings{xu2022anomaly,
  title={Anomaly Transformer: Time Series Anomaly Detection with Association Discrepancy},
  author={Xu, Jiehui and Wu, Haixu and Wang, Jianmin and Long, Mingsheng},
  booktitle={International Conference on Learning Representations},
  year={2022}
}

@article{yao2022kfreqgan,
  title={KfreqGAN: Unsupervised detection of sequence anomaly with adversarial learning and frequency domain information},
  author={Yao, Yueyue and Ma, Jianghong and Ye, Yunming},
  journal={Knowledge-Based Systems},
  volume={236},
  pages={107757},
  year={2022}
}

@inproceedings{deng2021graph,
  title={Graph neural network-based anomaly detection in multivariate time series},
  author={Deng, Ailin and Hooi, Bryan},
  booktitle={Proceedings of the AAAI Conference on Artificial Intelligence},
  pages={4027--4035},
  year={2021}
}

@article{blazquez2021review,
  title={A review on outlier/anomaly detection in time series data},
  author={Bl{\'a}zquez-Garc{\'\i}a, Ane and Conde, Angel and Mori, Usue and Lozano, Jose A},
  journal={ACM Computing Surveys},
  volume={54},
  number={3},
  pages={1--33},
  year={2021}
}

@inproceedings{ho2020denoising,
  title={Denoising diffusion probabilistic models},
  author={Ho, Jonathan and Jain, Ajay and Abbeel, Pieter},
  booktitle={Advances in Neural Information Processing Systems},
  pages={6840--6851},
  year={2020}
}

@article{zhang2021unsupervised,
  author={Zhang, Yuxin and Chen, Yiqiang and Wang, Jindong and Pan, Zhiwen},
  journal={IEEE Transactions on Knowledge and Data Engineering}, 
  title={Unsupervised Deep Anomaly Detection for Multi-Sensor Time-Series Signals}, 
  year={2023},
  volume={35},
  number={2},
  pages={2118-2132}
}

@inproceedings{su2019robust,
  title={Robust anomaly detection for multivariate time series through stochastic recurrent neural network},
  author={Su, Ya and Zhao, Youjian and Niu, Chenhao and Liu, Rong and Sun, Wei and Pei, Dan},
  booktitle={ACM SIGKDD Conference on Knowledge Discovery and Data Mining},
  pages={2828--2837},
  year={2019}
}

@inproceedings{abdulaal2021practical,
  title={Practical approach to asynchronous multivariate time series anomaly detection and localization},
  author={Abdulaal, Ahmed and Liu, Zhuanghua and Lancewicki, Tomer},
  booktitle={ACM SIGKDD Conference on Knowledge Discovery and Data Mining},
  pages={2485--2494},
  year={2021}
}

@inproceedings{hundman2018detecting,
  title={Detecting spacecraft anomalies using lstms and nonparametric dynamic thresholding},
  author={Hundman, Kyle and Constantinou, Valentino and Laporte, Christopher and Colwell, Ian and Soderstrom, Tom},
  booktitle={ACM SIGKDD Conference on Knowledge Discovery and Data Mining},
  pages={387--395},
  year={2018}
}

@inproceedings{mathur2016swat,
  title={SWaT: A water treatment testbed for research and training on ICS security},
  author={Mathur, Aditya P and Tippenhauer, Nils Ole},
  booktitle={International workshop on cyber-physical systems for smart water networks},
  pages={31--36},
  year={2016}
}

@inproceedings{li2021multivariate,
  title={Multivariate time series anomaly detection and interpretation using hierarchical inter-metric and temporal embedding},
  author={Li, Zhihan and Zhao, Youjian and Han, Jiaqi and Su, Ya and Jiao, Rui and Wen, Xidao and Pei, Dan},
  booktitle={ACM SIGKDD Conference on Knowledge Discovery and Data Mining},
  pages={3220--3230},
  year={2021}
}

@inproceedings{zhou2019beatgan,
  title={BeatGAN: Anomalous Rhythm Detection using Adversarially Generated Time Series.},
  author={Zhou, Bin and Liu, Shenghua and Hooi, Bryan and Cheng, Xueqi and Ye, Jing},
  booktitle={The International Joint Conference on Artificial Intelligence},
  pages={4433--4439},
  year={2019}
}

@article{park2018multimodal,
  title={A multimodal anomaly detector for robot-assisted feeding using an lstm-based variational autoencoder},
  author={Park, Daehyung and Hoshi, Yuuna and Kemp, Charles C},
  journal={IEEE Robotics and Automation Letters},
  volume={3},
  number={3},
  pages={1544--1551},
  year={2018},
  publisher={IEEE}
}

@inproceedings{zong2018deep,
  title={Deep autoencoding gaussian mixture model for unsupervised anomaly detection},
  author={Zong, Bo and Song, Qi and Min, Martin Renqiang and Cheng, Wei and Lumezanu, Cristian and Cho, Daeki and Chen, Haifeng},
  booktitle={International Conference on Learning Representations},
  year={2018}
}

@article{yairi2017data,
  title={A data-driven health monitoring method for satellite housekeeping data based on probabilistic clustering and dimensionality reduction},
  author={Yairi, Takehisa and Takeishi, Naoya and Oda, Tetsuo and Nakajima, Yuta and Nishimura, Naoki and Takata, Noboru},
  journal={IEEE Transactions on Aerospace and Electronic Systems},
  volume={53},
  number={3},
  pages={1384--1401},
  year={2017}
}

@inproceedings{shin2020itad,
  title={Itad: integrative tensor-based anomaly detection system for reducing false positives of satellite systems},
  author={Shin, Youjin and Lee, Sangyup and Tariq, Shahroz and Lee, Myeong Shin and Jung, Okchul and Chung, Daewon and Woo, Simon S},
  booktitle={ACM international conference on information and knowledge management},
  pages={2733--2740},
  year={2020}
}

@inproceedings{shen2020timeseries,
  title={Timeseries anomaly detection using temporal hierarchical one-class network},
  author={Shen, Lifeng and Li, Zhuocong and Kwok, James},
  booktitle={Advances in Neural Information Processing Systems},
  pages={13016--13026},
  year={2020}
}

@inproceedings{ruff2018deep,
  title={Deep one-class classification},
  author={Ruff, Lukas and Vandermeulen, Robert and Goernitz, Nico and Deecke, Lucas and Siddiqui, Shoaib Ahmed and Binder, Alexander and M{\"u}ller, Emmanuel and Kloft, Marius},
  booktitle={International conference on machine learning},
  pages={4393--4402},
  year={2018}
}

@inproceedings{tariq2019detecting,
  title={Detecting anomalies in space using multivariate convolutional LSTM with mixtures of probabilistic PCA},
  author={Tariq, Shahroz and Lee, Sangyup and Shin, Youjin and Lee, Myeong Shin and Jung, Okchul and Chung, Daewon and Woo, Simon S},
  booktitle={ACM SIGKDD Conference on Knowledge Discovery and Data Mining},
  pages={2123--2133},
  year={2019}
}

@inproceedings{tashiro2021csdi,
author = {Tashiro, Yusuke and Song, Jiaming and Song, Yang and Ermon, Stefano},
title = {CSDI: conditional score-based diffusion models for probabilistic time series imputation},
year = {2021},
isbn = {9781713845393},
booktitle = {Neural Information Processing Systems},
pages = {24804--24816},
}

@inproceedings{kingma2014adam,
  title={Adam: A method for stochastic optimization},
  author={Kingma, Diederik P and Ba, Jimmy},
  booktitle={International Conference on Learning Representations},
  year={2015}
}

@article{che2018recurrent,
  title={Recurrent neural networks for multivariate time series with missing values},
  author={Che, Zhengping and Purushotham, Sanjay and Cho, Kyunghyun and Sontag, David and Liu, Yan},
  journal={Scientific reports},
  volume={8},
  number={1},
  pages={1--12},
  year={2018},
  publisher={Nature Publishing Group}
}

@inproceedings{cao2018brits,
author = {Cao, Wei and Wang, Dong and Li, Jian and Zhou, Hao and Li, Yitan and Li, Lei},
title = {BRITS: bidirectional recurrent imputation for time series},
year = {2018},
booktitle = {Neural Information Processing Systems},
pages={6776--6786}
}

@inproceedings{luo2018multivariate,
author = {Luo, Yonghong and Cai, Xiangrui and Zhang, Ying and Xu, Jun and Yuan, Xiaojie},
title = {Multivariate time series imputation with generative adversarial networks},
year = {2018},
booktitle = {Neural Information Processing Systems},
pages={1603--1614}
}

@article{yoon2018estimating,
  title={Estimating missing data in temporal data streams using multi-directional recurrent neural networks},
  author={Yoon, Jinsung and Zame, William R and van der Schaar, Mihaela},
  journal={IEEE Transactions on Biomedical Engineering},
  volume={66},
  number={5},
  pages={1477--1490},
  year={2018}
}

@inproceedings{liu2019naomi,
author = {Liu, Yukai and Yu, Rose and Zheng, Stephan and Zhan, Eric and Yue, Yisong},
title = {NAOMI: non-autoregressive multiresolution sequence imputation},
year = {2019},
booktitle = {Neural Information Processing Systems},
pages = {11238--11248}
}

@inproceedings{fortuin2020gp,
  title={Gp-vae: Deep probabilistic time series imputation},
  author={Fortuin, Vincent and Baranchuk, Dmitry and R{\"a}tsch, Gunnar and Mandt, Stephan},
  booktitle={International conference on artificial intelligence and statistics},
  pages={1651--1661},
  year={2020}
}

@inproceedings{ramchandran2021longitudinal,
  title={Longitudinal variational autoencoder},
  author={Ramchandran, Siddharth and Tikhonov, Gleb and Kujanp{\"a}{\"a}, Kalle and Koskinen, Miika and L{\"a}hdesm{\"a}ki, Harri},
  booktitle={International conference on artificial intelligence and statistics},
  pages={3898--3906},
  year={2021}
}

@inproceedings{chandra2019regularised,
  title={Regularised encoder-decoder architecture for anomaly detection in ECG time signals},
  author={Chandra, Ashutosh and Kala, Rahul},
  booktitle={IEEE Conference on Information and Communication Technology},
  pages={1--6},
  year={2019}
}

@inproceedings{li2019mad,
  title={MAD-GAN: Multivariate anomaly detection for time series data with generative adversarial networks},
  author={Li, Dan and Chen, Dacheng and Jin, Baihong and Shi, Lei and Goh, Jonathan and Ng, See-Kiong},
  booktitle={International conference on artificial neural networks},
  pages={703--716},
  year={2019}
}

@inproceedings{geiger2020tadgan,
  title={TadGAN: Time series anomaly detection using generative adversarial networks},
  author={Geiger, Alexander and Liu, Dongyu and Alnegheimish, Sarah and Cuesta-Infante, Alfredo and Veeramachaneni, Kalyan},
  booktitle={Big Data},
  pages={33--43},
  year={2020}
}

@article{chen2023imdiffusion,
  title={ImDiffusion: Imputed Diffusion Models for Multivariate Time Series Anomaly Detection},
  author={Chen, Yuhang and Zhang, Chaoyun and Ma, Minghua and Liu, Yudong and Ding, Ruomeng and Li, Bowen and He, Shilin and Rajmohan, Saravan and Lin, Qingwei and Zhang, Dongmei},
  journal={Proceedings of the VLDB Endowment},
  volume={17},
  number={3},
  pages={359--372},
  year={2023}
}

@inproceedings{xiao2023imputation,
  title={Imputation-based Time-Series Anomaly Detection with Conditional Weight-Incremental Diffusion Models},
  author={Xiao, Chunjing and Gou, Zehua and Tai, Wenxin and Zhang, Kunpeng and Zhou, Fan},
  booktitle={ACM SIGKDD Conference on Knowledge Discovery and Data Mining},
  pages={2742--2751},
  year={2023}
}

@inproceedings{shi2015convolutional,
  title={Convolutional LSTM network: A machine learning approach for precipitation nowcasting},
  author={Shi, Xingjian and Chen, Zhourong and Wang, Hao and Yeung, Dit-Yan and Wong, Wai-Kin and Woo, Wang-chun},
  booktitle={Advances in Neural Information Processing Systems},
  year={2015},
  pages={802--810}
}

@inproceedings{zhao2020multivariate,
  title={Multivariate time-series anomaly detection via graph attention network},
  author={Zhao, Hang and Wang, Yujing and Duan, Juanyong and Huang, Congrui and Cao, Defu and Tong, Yunhai and Xu, Bixiong and Bai, Jing and Tong, Jie and Zhang, Qi},
  booktitle={IEEE International Conference on Data Mining},
  pages={841--850},
  year={2020}
}

@inproceedings{audibert2020usad,
  title={Usad: Unsupervised anomaly detection on multivariate time series},
  author={Audibert, Julien and Michiardi, Pietro and Guyard, Fr{\'e}d{\'e}ric and Marti, S{\'e}bastien and Zuluaga, Maria A},
  booktitle={ACM SIGKDD conference on knowledge discovery and data mining},
  pages={3395--3404},
  year={2020}
}

@inproceedings{sohl2015deep,
  title={Deep unsupervised learning using nonequilibrium thermodynamics},
  author={Sohl-Dickstein, Jascha and Weiss, Eric and Maheswaranathan, Niru and Ganguli, Surya},
  booktitle={International conference on machine learning},
  pages={2256--2265},
  year={2015}
}

@inproceedings{liutimer,
author = {Liu, Yong and Zhang, Haoran and Li, Chenyu and Huang, Xiangdong and Wang, Jianmin and Long, Mingsheng},
title = {Timer: generative pre-trained transformers are large time series models},
year = {2024},
booktitle = {International Conference on Machine Learning},
pages = {32369--32399},
}

@inproceedings{luo2024moderntcn,
  title={Moderntcn: A modern pure convolution structure for general time series analysis},
  author={Luo, Donghao and Wang, Xue},
  booktitle={International Conference on Learning Representations},
  year={2024}
}

@inproceedings{zhou2023one,
  title={One fits all: Power general time series analysis by pretrained lm},
  author={Zhou, Tian and Niu, Peisong and Sun, Liang and Jin, Rong and others},
  booktitle={Advances in Neural Information Processing Systems},
  pages={43322--43355},
  year={2023}
}

@inproceedings{wang2024drift,
author = {Wang, Chengsen and Zhuang, Zirui and Qi, Qi and Wang, Jingyu and Wang, Xingyu and Sun, Haifeng and Liao, Jianxin},
title = {Drift doesn't matter: dynamic decomposition with diffusion reconstruction for unstable multivariate time series anomaly detection},
year = {2023},
booktitle = {Proceedings of the International Conference on Neural Information Processing Systems},
pages = {10758--10774},
}

@article{pang2021deep,
  title={Deep learning for anomaly detection: A review},
  author={Pang, Guansong and Shen, Chunhua and Cao, Longbing and Hengel, Anton Van Den},
  journal={ACM computing surveys},
  volume={54},
  number={2},
  pages={1--38},
  year={2021}
}

@inproceedings{lai2021revisiting,
 author = {Lai, Kwei-Herng and Zha, Daochen and Xu, Junjie and Zhao, Yue and Wang, Guanchu and Hu, Xia},
 booktitle = {Proceedings of the Neural Information Processing Systems Track on Datasets and Benchmarks},
 title = {Revisiting Time Series Outlier Detection: Definitions and Benchmarks},
 year = {2021},
pages={1--13}
}

@inproceedings{hu2024unsupervised,
  title={Unsupervised anomaly detection for multivariate time series using diffusion model},
  author={Hu, Rongyao and Yuan, Xinyu and Qiao, Yan and Zhang, BenChu and Zhao, Pei},
  booktitle={IEEE International Conference on Acoustics, Speech and Signal Processing},
  pages={9606--9610},
  year={2024}
}

@inproceedings{cao2024timedit,
  title={TimeDiT: General-purpose Diffusion Transformers for Time Series Foundation Model},
  author={Cao, Defu and Ye, Wen and Liu, Yan},
  booktitle={International conference on machine learning},
  year={2024}
}

@article{xu2024calibrated,
  author={Xu, Hongzuo and Wang, Yijie and Jian, Songlei and Liao, Qing and Wang, Yongjun and Pang, Guansong},
  journal={IEEE Transactions on Knowledge and Data Engineering}, 
  title={Calibrated One-Class Classification for Unsupervised Time Series Anomaly Detection}, 
  year={2024},
  volume={36},
  number={11},
  pages={5723-5736}
}

@article{xu2023deep,
  title={Deep isolation forest for anomaly detection},
  author={Xu, Hongzuo and Pang, Guansong and Wang, Yijie and Wang, Yongjun},
  journal={IEEE Transactions on Knowledge and Data Engineering},
  volume={35},
  number={12},
  pages={12591--12604},
  year={2023},
  publisher={IEEE}
}

@inproceedings{xu2023fascinating,
  title={Fascinating supervisory signals and where to find them: Deep anomaly detection with scale learning},
  author={Xu, Hongzuo and Wang, Yijie and Wei, Juhui and Jian, Songlei and Li, Yizhou and Liu, Ning},
  booktitle={International Conference on Machine Learning},
  pages={38655--38673},
  year={2023}
}

@inproceedings{huang2022semi,
  title={A semi-supervised VAE based active anomaly detection framework in multivariate time series for online systems},
  author={Huang, Tao and Chen, Pengfei and Li, Ruipeng},
  booktitle={Proceedings of the ACM Web Conference},
  pages={1797--1806},
  year={2022}
}

@ARTICLE{wang2025mage,
  author={Wang, Weixu and Zhou, Xiaobo and Qiu, Tie and Wang, Lei},
  journal={IEEE Transactions on Industrial Informatics}, 
  title={MAGE: Multiperiodic Adaptive Graph Evolution Guided Anomaly Detection in Industrial IoT}, 
  year={2025},
  volume={21},
  number={8},
  pages={6126-6136},
}

@inproceedings{lan2025dig,
author = {Lan, Disen and Zhang, Guibin and Guo, Rongjin},
title = {Diffusion Graph Model for Time Series Anomaly Detection via Anomaly-aware Graph Sparsification and Augmentation},
year = {2025},
isbn = {9798400713316},
address = {New York, NY, USA},
booktitle = {Companion Proceedings of the ACM on Web Conference 2025},
pages = {2207–2214},
numpages = {8},

}

@article{gao2025egd,
title = {Enhanced graph diffusion learning with dynamic transformer for anomaly detection in multivariate time series},
journal = {Neurocomputing},
volume = {619},
pages = {129168},
year = {2025},
issn = {0925-2312},
author = {Rong Gao and Jiming Wang and Yonghong Yu and Jia Wu and Li Zhang},
}






\end{document}